\documentclass[10pt,twocolumn,letterpaper]{article}

\usepackage[pagenumbers]{cvpr} 

\usepackage{float}

\definecolor{cvprblue}{rgb}{0.21,0.49,0.74}
\usepackage[pagebackref,breaklinks,colorlinks,allcolors=cvprblue]{hyperref}

\usepackage{multirow}
\usepackage{xspace}
\newcommand{\xloom}{XLoom\xspace}
\usepackage{tabularx}
\usepackage{colortbl}
\definecolor{bestcolor}{RGB}{255,218,170}
\definecolor{secondcolor}{RGB}{255,242,204}
\newcolumntype{Y}{>{\centering\arraybackslash}X}
\newcommand{\first}[1]{\cellcolor{bestcolor}\textbf{#1}}
\newcommand{\second}[1]{\cellcolor{secondcolor}#1}

\definecolor{xinpurple}{RGB}{120,40,200}

\def\confName{CVPR}
\def\confYear{2027}

\title{XLoom: Weaving One Shared Transformer Through Encoder and Decoder for 0.1M-Parameter Crack Segmentation}

\author{%
Xin Xing$^{\dagger}$ \quad%
Zhexiao Xiong$^{\ddagger}$ \quad%
Peng Jiang$^{\S}$ \quad%
Jong-Hoon Youn$^{\dagger}$ \quad%
Xiaomin Lin$^{\P}$ \quad%
Nathan Jacobs$^{\ddagger}$\\[4pt]
{\small $^{\dagger}$University of Nebraska Omaha \quad%
$^{\ddagger}$Washington University in St.~Louis \quad%
$^{\S}$University of Denver \quad%
$^{\P}$University of South Florida}%
}

\begin{document}
\maketitle
\begin{abstract}
Crack segmentation is essential for structural inspection and maintenance, and a classic application of efficient AI on resource-constrained edge devices. Recent methods use Mamba-based state space models (SSMs) to balance accuracy and efficiency, but still require millions of parameters. We take a different path and ask how far a transformer can be shrunk through parameter sharing. Sharing the transformer removes 53.6\% of the parameters with only a slight drop in performance. We therefore propose XLoom, an ultra-light crack segmentation model with only ${\sim}$0.1\,M parameters. XLoom weaves one two-block transformer through two encoder and two decoder stages at two resolutions, each stage pooling its features into a fixed $14{\times}14$ token grid, so the transformer's cost does not grow with the input size. Inside the shared transformer, a routed multi-head subspace attention (RMSA) uses 47\% fewer parameters than standard multi-head self-attention. Compared with 14 recent methods on four benchmarks, XLoom has the fewest parameters, achieves new state-of-the-art results on Crack500 (79.75\% mIoU) and CrackMap (83.05\% mIoU), and is competitive on DeepCrack and TUT. Code and checkpoints will be released upon publication.
\end{abstract}    
\section{Introduction}
\label{sec:intro}
\begin{figure}[t]
  \centering
  \includegraphics[width=\linewidth]{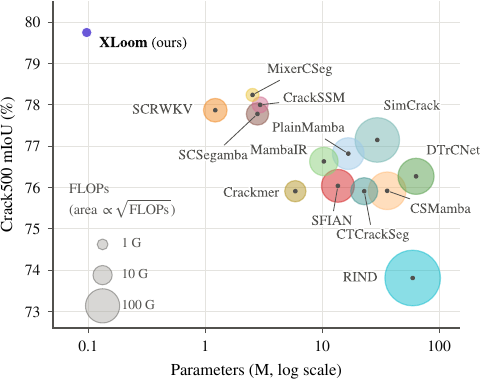}
  \caption{Visualization of the accuracy--efficiency trade-off on Crack500~\cite{zhang2016crack500,yang2020fphbn}:
  mIoU \vs parameters (M) of \xloom and state-of-the-art crack segmentation methods. Among these methods, \xloom\ achieves the highest mIoU with the fewest parameters and FLOPs.}
  \label{fig:tradeoff}
\vspace{-4mm}
\end{figure}

Deep learning models with large numbers of parameters have achieved superior performance on various vision
tasks~\cite{dosovitskiy2021vit,liu2021swin}. However, many real-world computer vision applications require deploying
these models on resource-constrained edge devices, which has motivated the study of efficient
AI~\cite{howard2017mobilenets,sandler2018mobilenetv2,mehta2022mobilevit,cai2023efficientvit}. The goal of efficient AI is to strike a good trade-off between performance and efficiency, and crack segmentation is a typical efficient AI application. For crack inspection and maintenance of roads, bridges, and buildings, the model needs to find thin and long cracks at the pixel level, while the images are often captured and processed on resource-limited devices such as drones or handheld devices.

Existing crack segmentation methods still struggle with this trade-off. CNN-based methods~\cite{zou2019deepcrack,liu2019deepcrack,yang2020fphbn} capture local details well, but their receptive field is
local, so they have difficulty following long and curved cracks. Transformer-based and hybrid
methods~\cite{liu2021crackformer,tao2023ctcrackseg,xiang2023dtrcnet,wang2024crackmer} can model long-range dependency, but
the cost of self-attention grows quadratically with the number of tokens, which makes them expensive on high-resolution
crack images. Recently, many methods turn to
Mamba-based state space models~\cite{gu2024mamba,liu2024vmamba,liu2025scsegamba,zhao2026mixercseg,gu2026crackssm} or
RWKV~\cite{duan2025visionrwkv,zhang2026scrwkv}, whose cost is linear in the number of tokens. However, as shown in
Fig.~\ref{fig:tradeoff}, these methods still need more than one million parameters.

To cut the parameters further while keeping high accuracy on thin and long cracks, we revisit the design of CNN-transformer hybrid segmentation models. A common way to add global context to a U-shaped network is to give each stage that needs it its own transformer. We build such an unshared variant of our network, in which four transformers take 71\% of the parameters. On Crack500~\cite{zhang2016crack500, yang2020fphbn}, replacing the four transformers by a single shared one removes 53.6\% of the parameters, while mIoU drops by only 0.19 (Table~\ref{tab:sharing}). This indicates that the four transformers play overlapping roles and can cover for each other, so a single transformer shared by the four stages is enough for the whole network. 

Based on this finding, we propose \xloom, an ultra-light crack segmentation model with only ${\sim}$0.1\,M parameters (Fig.~\ref{fig:tradeoff}). Our design idea is simple: lightweight convolution layers extract local features, and a
transformer refines them with long-range dependency. \xloom uses only one two-block transformer and shares it across two encoder and two decoder stages at two resolutions, which we call Loom stages. Each Loom stage pools its features into the same fixed $14{\times}14$ token grid (Fig.~\ref{fig:loom}), so the cost of the shared transformer does not grow with the input size, which removes the quadratic growth of self-attention discussed above. To further cut the parameters of the shared transformer, we design a routed multi-head subspace attention (RMSA), where each head only attends to its own channel subspace and a router weights the heads for each image. Our main contributions are as follows:
\begin{itemize}
   \item We propose \xloom, an ultra-light crack segmentation network with only 0.097\,M parameters. Based on our finding
  that stage-specific transformers are largely redundant, \xloom shares one two-block transformer across two encoder and two decoder stages at two resolutions, so it models long-range dependency with very few parameters. For the rest of the network, we design three lightweight convolutional modules: RepStrip blocks with square, dilated and strip kernels for thin cracks in the encoder, low-resolution gates (LRG) with a learnable floor for the skips, and SplitFuse blocks that
  run the decoder branch at low resolution. 
   \item We design the Loom stage, which pools features into a fixed token grid so that the cost of the shared transformer does not grow with the input size. Inside this transformer, our routed multi-head subspace attention (RMSA) lets each head attend to its own channel subspace and weights the heads per image, with 47\% fewer parameters than standard multi-head self-attention.
    \item Experimental results on four benchmarks show that \xloom has the fewest parameters among 14 recent methods, achieves the best mIoU among them on Crack500~\cite{zhang2016crack500,yang2020fphbn} and CrackMap~\cite{katsamenis2023crackmap}, and is competitive on DeepCrack~\cite{liu2019deepcrack} and TUT~\cite{liu2026crackscf}.
\end{itemize}

\section{Related Work}
\label{sec:related}
\subsection{Crack Segmentation and Efficient Models}
Early crack detection methods use handcrafted features with minimal spanning trees~\cite{zou2012cracktree} or random structured forests~\cite{shi2016cfd}. Later, deep learning methods first classify image patches~\cite{zhang2016crack500} and then adapt multi-scale edge detectors, such as HED~\cite{xie2015hed} and RCF~\cite{liu2017rcf}, into crack networks
with hierarchical feature fusion~\cite{zou2019deepcrack,liu2019deepcrack,yang2020fphbn,cheng2024sfian}. The general edge detector RINDNet~\cite{pu2021rindnet} and SimCrack~\cite{jaziri2024simcrack}, which learns from fractal-based crack simulation, are also used as baselines. To model long-range dependency, transformer-based and hybrid methods~\cite{liu2021crackformer,tao2023ctcrackseg,xiang2023dtrcnet,wang2024crackmer,gobena2026litecrackseg,zim2025efficientcracknet} combine convolution with self-attention, but the cost of self-attention is quadratic. Recent methods reduce this cost with linear-time token mixers, such as Mamba~\cite{gu2024mamba,liu2024vmamba} in SCSegamba~\cite{liu2025scsegamba}, MixerCSeg~\cite{zhao2026mixercseg}, CrackSSM~\cite{gu2026crackssm}
and generic vision models~\cite{liu2024cmunet,yang2024plainmamba,guo2024mambair}, or Vision-RWKV~\cite{duan2025visionrwkv} in SCRWKV~\cite{zhang2026scrwkv}. Although these methods have made good progress, most of them still need millions of parameters. 

Beyond crack segmentation, many efficient models make each layer cheaper. Efficient CNNs use depthwise-separable
convolution and channel shuffle~\cite{howard2017mobilenets,sandler2018mobilenetv2,zhang2018shufflenet,ma2018shufflenetv2},
and structural re-parameterization lowers the inference cost by folding training-time multi-branch blocks into fewer and
simpler operators~\cite{ding2019acnet,ding2021repvgg,ding2021dbb,vasu2023mobileone}. Efficient vision transformers reduce
the cost of attention~\cite{mehta2022mobilevit,cai2023efficientvit,liu2023efficientvit,yun2024shvit}, as do
SegFormer~\cite{xie2021segformer} and SegNeXt~\cite{guo2022segnext} for semantic segmentation.
UNeXt~\cite{valanarasu2022unext}, MK-UNet~\cite{rahman2025mkunet} and UltraLight VM-UNet~\cite{wu2025ultralight} build
lightweight U-shaped networks for medical image segmentation, a task different from crack segmentation.
\xloom also uses depthwise-separable convolution and re-parameterization to make its convolution layers cheaper, but its
main idea is to cut the number of distinct weights by sharing one transformer across stages.

\subsection{Parameter Sharing}
Sharing weights across depth is not new. Recurrent convolutional networks~\cite{liang2015rcnn,kim2016drcn,liao2016bridging,alom2019r2unet} reuse convolutions over iterations, and Universal Transformers~\cite{dehghani2019universal}, ALBERT~\cite{lan2020albert} and related
work~\cite{reid2021subformer,takase2023lessons,bai2019deq} share transformer layers in sequence models. SReT~\cite{shen2022sret} and MiniViT~\cite{zhang2022minivit} use the same idea to compress vision transformers. All these works reuse a block within one stage at one resolution, whereas \xloom reuses one transformer in four stages at two resolutions, separated by convolutions, pooling and upsampling, in both the encoder and the decoder.
\begin{figure*}[!t]
\centering
\includegraphics[width=0.9\textwidth]{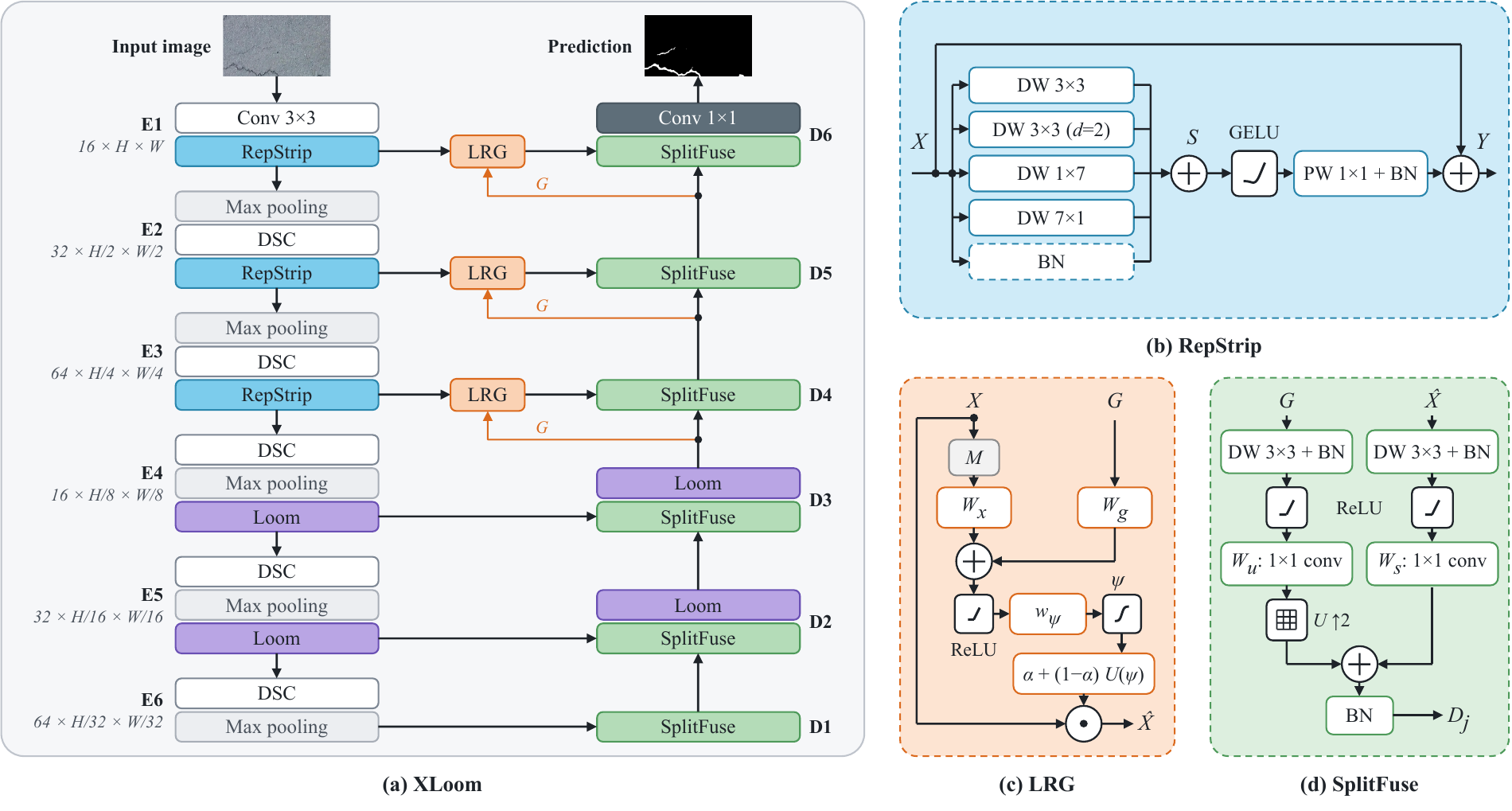}
\caption{Illustration of the XLoom architecture. (a) XLoom. (b) RepStrip block. (c) LRG skip connection. (d) SplitFuse block. The Loom stage is shown in Fig.~\ref{fig:loom}.}
\label{fig:architecture}
\vspace{-2mm}
\end{figure*}
\section{Approach}
\label{sec:approach}

\subsection{Model Architecture}
\label{sec:architecture}
Figure~\ref{fig:architecture}(a) illustrates the architecture of \xloom, a U-Net with six encoder and six decoder stages. Unless stated otherwise, max pooling uses a $2{\times}2$ kernel with stride 2, and the depthwise-separable convolution (DSC)~\cite{chollet2017xception,howard2017mobilenets} consists of a $3{\times}3$ depthwise (DW) convolution, a batch normalization (BN) layer with ReLU, a $1{\times}1$ pointwise (PW) convolution, and another BN layer.

Our design follows a simple idea: lightweight convolutions extract local features, and a transformer then refines them with long-range context. In the encoder, the three high-resolution stages (E1--E3) are purely convolutional and end with a re-parameterizable strip convolution (RepStrip) block (Fig.~\ref{fig:architecture}(b)), whose strip kernels target thin and elongated cracks. Before this block, E1 applies a $3{\times}3$ convolution with BN and ReLU, whereas E2 and E3 apply max pooling and a DSC. The three low-resolution stages (E4--E6) apply a DSC and max pooling, and E4 and E5 end with a Loom stage (Fig.~\ref{fig:loom}(a)), where the transformer models dependencies across the whole image. Each decoder stage D$j$ ($j\,{=}\,1,\ldots,6$) is a SplitFuse block (Fig.~\ref{fig:architecture}(d)) that fuses the previous decoder output $\mathbf{D}_{j-1}$ with the skip $\mathbf{E}_{7-j}$, except that D1 fuses the bottleneck E6 with itself. As in the encoder, the low-resolution stages D2 and D3 end with a Loom stage, while the high-resolution stages D4--D6 recover details from the skips of E1--E3, which pass through LRG gates (Fig.~\ref{fig:architecture}(c)); the other skips are identities. All four Loom stages share one transformer $T$. The channel width follows 16, 32, 64 and restarts at 16 at $H/8$ for an $H{\times}W$ input. Finally, a $1{\times}1$ convolution produces the output mask.

\subsection{RepStrip}
\label{sec:repstrip}
Cracks are thin and elongated, so the high-resolution encoder stages need receptive fields that follow them over long distances at a low cost. For stages E1--E3, we design the RepStrip block (Fig.~\ref{fig:architecture}(b)), a residual block of width $C$ whose parallel depthwise branches combine a square, a dilated and two strip kernels. During training, it computes

\begin{align}
  \mathbf{S} &= \mathrm{BN}(\mathbf{X}) + \textstyle\sum_{b\in\mathcal{B}}\mathrm{BN}_b\big(\mathrm{DW}_b(\mathbf{X})\big),
  \label{eq:repstrip_s}\\
  \mathbf{Y} &= \mathbf{X} + \mathrm{BN}\big(\mathrm{PW}(\mathrm{GELU}(\mathbf{S}))\big),
  \label{eq:repstrip_y}
\end{align}

where DW$_b$ are bias-free depthwise convolutions with kernels $b\in\mathcal{B}$, namely $3{\times}3$, $3{\times}3$ with dilation~2, $1{\times}7$ and $7{\times}1$, $\mathrm{BN}(\mathbf{X})$ is a BN-only identity branch, and PW is a bias-free $1{\times}1$ convolution ($C{\to}C$). The strip kernels target elongated structures such as cracks~\cite{guo2022segnext, liu2026rethinking}, the dilated kernel enlarges the receptive field, and the identity branch eases optimization~\cite{ding2021repvgg}. Since $\mathbf{S}$ is linear in $\mathbf{X}$ at inference, the block is re-parameterized~\cite{ding2021repvgg,ding2019acnet,ding2021dbb}: each $\mathrm{BN}_b$ is folded into its kernel, the identity $\mathrm{BN}$ into the center tap of the undilated $3{\times}3$ kernel, and all biases into one. We keep the BN layer after PW and do not merge the four depthwise kernels into one $7{\times}7$ kernel, which would need 49 instead of 32 multiply-accumulates per pixel and channel.

\subsection{Loom Stage}
\label{sec:loom}

\begin{figure*}[!t]
\centering
\includegraphics[width=0.9\textwidth]{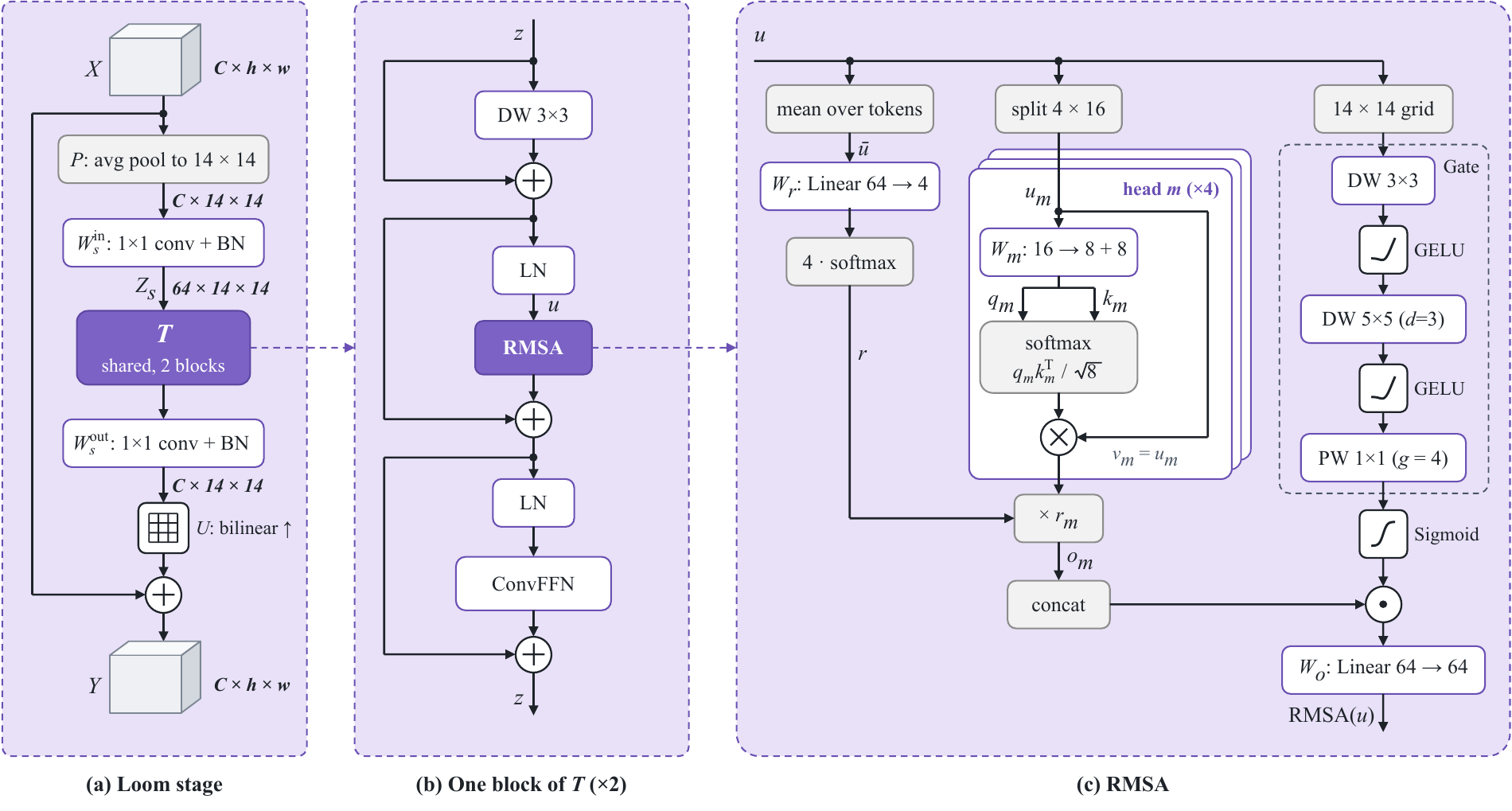}
\caption{Illustration of the Loom stage. (a) A Loom stage pools its input to a $14{\times}14$ grid and calls the shared transformer $T$. (b) One of the two blocks of $T$. (c) Routed multi-head subspace attention (RMSA).}
\label{fig:loom}
\vspace{-2mm}
\end{figure*}

Since the convolutional stages see only local neighborhoods, we propose the Loom stage to add global context to a feature map at a fixed cost, with all four Loom stages calling the same transformer $T$ (Fig.~\ref{fig:loom}(a)). Let
$\mathbf{X}\in\mathbb{R}^{C\times h\times w}$ be the input of Loom stage $s\in\{\mathrm{E4},\mathrm{E5},\mathrm{D2},\mathrm{D3}\}$, and let $d=64$ be the token dimension:

\begin{alignat}{2}
  &\mathbf{Z}_s &&= \mathrm{BN}^{\mathrm{in}}_s\big(\mathbf{W}^{\mathrm{in}}_s\,\mathcal{P}_k(\mathbf{X})\big),
  \label{eq:loom_in}\\
  &\mathbf{Y}   &&= \mathbf{X} + \mathcal{U}\Big(\mathrm{BN}^{\mathrm{out}}_s\big(\mathbf{W}^{\mathrm{out}}_s\,T(\mathbf{Z}_s)\big)\Big),
  \label{eq:loom_out}
\end{alignat}

where $\mathcal{P}_k$ is adaptive average pooling to $k{\times}k$ with $k=14$,
$\mathbf{W}^{\mathrm{in}}_s\in\mathbb{R}^{d\times C}$ and $\mathbf{W}^{\mathrm{out}}_s\in\mathbb{R}^{C\times d}$ are bias-free $1{\times}1$ convolutions, and $\mathcal{U}$ is bilinear upsampling to $h{\times}w$. Because $\mathcal{P}_k$ pools every input to the same grid, the pooled map
$\mathbf{Z}_s\in\mathbb{R}^{d\times14\times14}$ always gives $N=196$ tokens of dimension $d$ for $T$, whose output tokens are reshaped back to the $14{\times}14$ grid. Only $T$ is shared, while the stage-specific projections and their BN layers map the $C\in\{16,32\}$ channels of each stage into a common token space and back, so one transformer serves stages of two resolutions in the encoder and decoder.

\paragraph{Transformer $T$.}
$T$ consists of two blocks (Fig.~\ref{fig:loom}(b)), each of which updates the tokens $\mathbf{z}\in\mathbb{R}^{N\times d}$ of $\mathbf{Z}_s$ as

\begin{align}
  \mathbf{z} &\leftarrow \mathbf{z} + \mathrm{DW}_{3\times3}(\mathbf{z}),
  \label{eq:cpe}\\
  \mathbf{z} &\leftarrow \mathbf{z} + \mathrm{RMSA}\big(\mathrm{LN}(\mathbf{z})\big), \label{eq:attn}\\
  \mathbf{z} &\leftarrow \mathbf{z} + \mathrm{FFN}\big(\mathrm{LN}(\mathbf{z})\big), \label{eq:ffn}
\end{align}

where LN is layer normalization, routed multi-head subspace attention (RMSA) is described below, and
$\mathrm{FFN}$ is a ConvFFN~\cite{wang2022pvtv2,xie2021segformer} with $\mathbf{W}_1,\mathbf{W}_2\in\mathbb{R}^{d\times d}$.
Since $\mathrm{DW}_{3\times3}$, like the depthwise convolution in the FFN, runs on the $14{\times}14$ grid, Eq.~\eqref{eq:cpe} acts as a conditional positional encoding~\cite{chu2023cpvt}. Sharing $T$ instead of using four stage-specific transformers removes 53.6\% of the parameters with only a slight drop in accuracy (Table~\ref{tab:sharing}).

\vspace{-4mm}
\paragraph{Routed multi-head subspace attention (RMSA).}
In standard multi-head self-attention (MHSA), every head projects all channels into its queries, keys and values, which makes these projections the main parameter cost of a lightweight transformer, and all heads contribute equally to every image. Inspired by mixture-of-experts routing over attention heads~\cite{zhang2022moa,jin2025moh}, we propose RMSA (Fig.~\ref{fig:loom}(c)) with three designs.
First, RMSA splits $\mathbf{u}=\mathrm{LN}(\mathbf{z})$ channel-wise into four disjoint subspaces $\mathbf{u}_m\in\mathbb{R}^{N\times16}$, $m=1,\dots,4$, and gives each head its own subspace, so each channel is attended to by exactly one head~\cite{liu2023efficientvit,yun2024shvit,saini2020ulsam}. Head $m$ uses its subspace itself as values ($\mathbf{v}_m=\mathbf{u}_m$), and since it sees only 16 channels, it computes its query $\mathbf{q}_m$ and key $\mathbf{k}_m$ with a small projection, $[\mathbf{q}_m,\mathbf{k}_m]=\mathbf{u}_m\mathbf{W}_m$ with $\mathbf{W}_m\in\mathbb{R}^{16\times16}$
($\mathbf{q}_m,\mathbf{k}_m\in\mathbb{R}^{N\times8}$).
Second, instead of weighting the heads per token as in~\cite{zhang2022moa,jin2025moh}, a router computes one set of head weights per image from the mean $\bar{\mathbf{u}}\in\mathbb{R}^{d}$ of the $N$ tokens:

\begin{equation}
  \mathbf{r} = 4\cdot\mathrm{softmax}\big(\mathbf{W}_r\,\bar{\mathbf{u}}+\mathbf{b}_r\big)\in\mathbb{R}^{4},
  \label{eq:router}
\end{equation}
where $\mathbf{W}_r\in\mathbb{R}^{4\times d}$ and $\mathbf{b}_r\in\mathbb{R}^{4}$ are zero-initialized,
so training starts from $\mathbf{r}=(1,1,1,1)$, \ie, equally weighted heads as in MHSA. With $r_m$ the $m$-th entry of
$\mathbf{r}$, head $m$ outputs
\begin{equation}
  \mathbf{o}_m = r_m\,\mathrm{softmax}\big(\mathbf{q}_m\mathbf{k}_m^{\top}/\sqrt{8}\big)\,\mathbf{u}_m.
  \label{eq:head}
\end{equation}
Third, since the values are not projected, a light convolutional gate modulates the concatenated heads per token and
channel before the output projection:
\begin{equation}
  \mathrm{RMSA}(\mathbf{u}) = \big(\sigma(\mathrm{Gate}(\mathbf{u}))\odot[\mathbf{o}_1,\dots,\mathbf{o}_4]\big)\mathbf{W}_o+\mathbf{b}_o,
  \label{eq:rmsa}
\end{equation}
with $\sigma$ the sigmoid, $\mathbf{W}_o\in\mathbb{R}^{d\times d}$ and $\mathbf{b}_o\in\mathbb{R}^{d}$. Gate operates on the $14{\times}14$ grid and consists
of a $3{\times}3$ depthwise convolution and a $5{\times}5$ depthwise convolution with dilation 3, each followed by GELU, and a $1{\times}1$
convolution with 4 groups. Its $15{\times}15$ receptive field is as large as the grid, so
$\sigma(\mathrm{Gate}(\mathbf{u}))$ acts as a convolutional attention~\cite{guo2022segnext}.
Although the router and the gate add parameters, the subspace heads keep one RMSA layer at 8,836 parameters, 47\% fewer than a standard four-head MHSA of the same width (16,640).

\subsection{LRG Skip Connection}
\label{sec:lrg}
Inspired by Attention U-Net~\cite{oktay2018attention}, we propose low-resolution gates (LRG) for the three highest-resolution skips, \ie, those from E1, E2 and E3 to their paired decoder stages D6, D5 and D4, whereas the skips from E4--E6 are identities. As in that work, each gate is computed on the coarser grid of the decoder feature and only its one-channel map is upsampled, so the skip keeps its full resolution and the gate adds little computation. Unlike Attention U-Net, LRG uses grouped $3{\times}3$ instead of $1{\times}1$ input projections and adds a learnable per-channel floor, which lets each skip channel pass a fraction of its value even where the gate map is close to zero.

For each decoder stage D$j$ with $j \in \{4,5,6\}$, the skip feature $\mathbf{X}=\mathbf{E}_{7-j}\in\mathbb{R}^{C_s\times 2h\times 2w}$ is gated by the decoder feature $\mathbf{G}=\mathbf{D}_{j-1}\in\mathbb{R}^{C_u\times h\times w}$ as follows:

\begin{align}
  \mathbf{A} &= \mathrm{ReLU}\big(\mathrm{BN}(\mathbf{W}_g*\mathbf{G})
               + \mathrm{BN}(\mathbf{W}_x*\mathcal{M}(\mathbf{X}))\big), \label{eq:lrg_a}\\
  \boldsymbol{\psi} &= \sigma\big(\mathrm{BN}(\mathbf{w}_\psi^{\top}\mathbf{A})\big)\in\mathbb{R}^{1\times h\times w}, \label{eq:lrg_psi}\\
  \hat{\mathbf{X}} &= \mathbf{X}\odot\big(\boldsymbol{\alpha}+(1-\boldsymbol{\alpha})\,\mathcal{U}(\boldsymbol{\psi})\big),
  \quad \boldsymbol{\alpha}=\sigma(\mathbf{a}), \label{eq:lrg_out}
\end{align}

where $\mathcal{M}$ is $2{\times}2$ max pooling to the $h{\times}w$ grid of $\mathbf{G}$, $\mathcal{U}$ is bilinear upsampling to the
grid of $\mathbf{X}$, $\mathbf{W}_g$ and $\mathbf{W}_x$ are bias-free grouped $3{\times}3$ convolutions to $C_s/2$ channels,
$\mathbf{w}_\psi$ is a $1{\times}1$ convolution to one channel, and $\mathbf{a}\in\mathbb{R}^{C_s}$ holds the per-channel floor logits, initialized to $-0.85$ ($\boldsymbol{\alpha}=0.2994$).

\subsection{SplitFuse Block}
\label{sec:splitfuse}
Because a standard U-Net decoder upsamples the decoder feature, concatenates it with the skip and convolves the result at the skip resolution, most of its compute is spent at high resolution. To reduce this cost, SplitFuse (Fig.~\ref{fig:architecture}(d)) splits the convolution into a decoder branch and a skip branch and fuses them by addition, so that the decoder branch runs at low resolution and only its output is upsampled. Given the output $\mathbf{G}\in\mathbb{R}^{C_u\times h\times w}$ of the previous decoder stage and the (gated) skip
$\hat{\mathbf{X}}\in\mathbb{R}^{C_s\times 2h\times 2w}$ from the corresponding encoder stage, it computes

\vspace{-2mm}
\begin{equation}
  \mathbf{D}_j = \mathrm{BN}\Big(\mathcal{U}\big(\mathbf{W}_u\,\phi_u(\mathbf{G})\big) + \mathbf{W}_s\,\phi_s(\hat{\mathbf{X}})\Big),
  \label{eq:splitfuse}
\end{equation}

where $\phi_u$ and $\phi_s$ are two separate $3{\times}3$ depthwise convolutions, each followed by BN and ReLU,
$\mathbf{W}_u$ and $\mathbf{W}_s$ are bias-free $1{\times}1$ convolutions, and $\mathcal{U}$ is bilinear $2{\times}$ upsampling (omitted at D1, which fuses E6 with itself). Since depthwise and $1{\times}1$ convolutions both decompose over a concatenation, SplitFuse has as many parameters as a DSC on the concatenated upsampled feature and skip but runs its decoder branch at $h{\times}w$.

\subsection{Objective Function}
\label{sec:objective}
Following SCSegamba~\cite{liu2025scsegamba}, we train \xloom\ with a combination of the Dice loss~\cite{sudre2017generalised} and the binary cross-entropy (BCE) loss:
\begin{equation}
\mathcal{L} = \lambda_1 \, \mathcal{L}_{\text{Dice}} + \lambda_2 \, \mathcal{L}_{\text{BCE}},
\label{eq:loss}
\end{equation}
where $\lambda_1 = 0.17$ and $\lambda_2 = 0.83$ are the weights used in the official code of SCSegamba.
\section{Experiments}
\label{sec:exp}

\begin{table*}[t!]
\centering
\footnotesize
\setlength{\tabcolsep}{3pt}
\setlength{\aboverulesep}{0pt}
\setlength{\belowrulesep}{0pt}
\renewcommand{\arraystretch}{1.1}
\begin{tabularx}{\textwidth}{l|YYYYYY|YYYYYY}
\toprule
Methods & \multicolumn{6}{c|}{Crack500} & \multicolumn{6}{c}{DeepCrack} \\
\cline{2-13}
 & ODS & OIS & P & R & F1 & mIoU & ODS & OIS & P & R & F1 & mIoU \\
\hline
RIND~\cite{pu2021rindnet} & 64.69 & 64.83 & 69.98 & 72.45 & 71.19 & 73.81 & 80.87 & 82.67 & 78.96 & 89.20 & 83.77 & 83.91 \\
SFIAN~\cite{cheng2024sfian} & 69.77 & 73.48 & 69.83 & 77.42 & 73.43 & 76.04 & 86.16 & 89.28 & 85.49 & 86.92 & 86.20 & 87.76 \\
CTCrackSeg~\cite{tao2023ctcrackseg} & 69.41 & 70.59 & 69.40 & 77.48 & 73.22 & 75.91 & 88.19 & 89.04 & 90.11 & 88.95 & 89.52 & 89.25 \\
DTrCNet~\cite{xiang2023dtrcnet} & 70.12 & 72.41 & 65.27 & \first{82.80} & 73.57 & 76.27 & 84.73 & 85.12 & 89.05 & 82.51 & 85.66 & 86.61 \\
Crackmer~\cite{wang2024crackmer} & 69.33 & 70.97 & 69.85 & 75.72 & 72.67 & 75.91 & 87.12 & 87.85 & 89.46 & 87.83 & 88.64 & 88.44 \\
SimCrack~\cite{jaziri2024simcrack} & 71.27 & 73.08 & 70.93 & 79.84 & 75.16 & 77.15 & 85.70 & 87.22 & 89.84 & 85.49 & 87.61 & 87.44 \\
CSMamba~\cite{liu2024cmunet} & 69.31 & 71.62 & 68.58 & 78.23 & 73.15 & 75.92 & 87.38 & 87.66 & 90.25 & 88.63 & 89.43 & 88.63 \\
PlainMamba~\cite{yang2024plainmamba} & 70.35 & 71.73 & 71.70 & 75.57 & 73.58 & 76.82 & 86.46 & 86.68 & 90.50 & 86.59 & 88.50 & 87.88 \\
MambaIR~\cite{guo2024mambair} & 70.43 & 71.89 & 72.04 & 76.81 & 74.35 & 76.63 & 87.96 & 88.40 & 90.56 & 88.95 & 89.75 & 89.07 \\
SCSegamba~\cite{liu2025scsegamba} & 72.44 & 73.70 & \second{72.70} & 78.59 & 75.53 & 77.78 & 89.38 & 89.90 & 90.97 & 91.24 & 91.10 & 90.22 \\
CrackSSM~\cite{gu2026crackssm} & 72.6 & \second{76.0} & \second{72.7} & 80.5 & 76.4 & 78.0 & 90.2 & 91.4 & \second{91.8} & 91.8 & 91.8 & 90.9 \\
MixerCSeg~\cite{zhao2026mixercseg} & 72.81 & 74.83 & -- & -- & 77.55 & 78.24 & 90.94 & 91.97 & -- & -- & 92.05 & 91.51 \\
SCRWKV~\cite{zhang2026scrwkv} & 72.56 & 74.47 & 70.13 & \second{81.80} & 75.52 & 77.87 & \first{92.54} & \second{93.07} & \first{92.11} & \second{95.20} & \first{93.63} & \first{92.89} \\
RIFT-T~\cite{liu2026rethinking} & \second{74.3} & 75.5 & -- & -- & \second{78.4} & \second{79.2} & 91.5 & 92.2 & -- & -- & 92.4 & 92.0 \\
\textbf{\xloom\ (Ours)} & \first{75.12} & \first{76.11} & \first{79.07} & 79.24 & \first{79.16} & \first{79.75} & \second{92.28} & \first{93.22} & 89.22 & \first{96.24} & \second{92.60} & \second{92.68} \\
\hline
Methods & \multicolumn{6}{c|}{CrackMap} & \multicolumn{6}{c}{TUT} \\
\cline{2-13}
 & ODS & OIS & P & R & F1 & mIoU & ODS & OIS & P & R & F1 & mIoU \\
\hline
RIND~\cite{pu2021rindnet} & 67.45 & 69.43 & 60.23 & 75.86 & 66.99 & 74.25 & 75.31 & 78.91 & 78.72 & 76.65 & 77.67 & 80.51 \\
SFIAN~\cite{cheng2024sfian} & 72.00 & 74.65 & 67.15 & 76.68 & 71.60 & 77.48 & 72.90 & 75.13 & 77.15 & 73.67 & 75.37 & 78.96 \\
CTCrackSeg~\cite{tao2023ctcrackseg} & 72.89 & 73.73 & 69.11 & 76.69 & 72.70 & 77.85 & 79.40 & 79.96 & 82.02 & 81.95 & 81.99 & 83.01 \\
DTrCNet~\cite{xiang2023dtrcnet} & 73.28 & 74.13 & 69.12 & 76.81 & 72.76 & 78.12 & 79.87 & 80.73 & 79.72 & 84.41 & 82.02 & 83.31 \\
Crackmer~\cite{wang2024crackmer} & 73.95 & 74.37 & 72.29 & 74.67 & 73.46 & 78.60 & 74.29 & 76.40 & 75.01 & 76.56 & 75.78 & 79.66 \\
SimCrack~\cite{jaziri2024simcrack} & 75.59 & 76.25 & 73.80 & 76.72 & 75.23 & 79.63 & 79.84 & 80.90 & 80.51 & 83.71 & 82.08 & 83.34 \\
CSMamba~\cite{liu2024cmunet} & 73.71 & 74.13 & 70.53 & 76.63 & 73.46 & 78.41 & 78.79 & 79.46 & 79.47 & 83.53 & 81.46 & 82.63 \\
PlainMamba~\cite{yang2024plainmamba} & 71.50 & 71.89 & 66.49 & 76.16 & 70.99 & 76.99 & 78.67 & 79.67 & 77.01 & 85.23 & 81.02 & 82.53 \\
MambaIR~\cite{guo2024mambair} & 73.32 & 73.47 & 75.69 & 70.13 & 72.80 & 78.34 & 78.61 & 79.30 & 78.77 & 83.87 & 81.25 & 82.49 \\
SCSegamba~\cite{liu2025scsegamba} & 77.41 & 77.66 & \second{76.29} & 77.27 & 76.78 & 80.94 & 82.04 & 82.55 & 82.41 & 85.45 & 83.90 & 84.79 \\
CrackSSM~\cite{gu2026crackssm} & -- & -- & -- & -- & -- & -- & \first{82.6} & \first{83.8} & \first{82.7} & \second{86.4} & \first{84.5} & \second{85.1} \\
MixerCSeg~\cite{zhao2026mixercseg} & \second{77.81} & 78.06 & -- & -- & \second{78.17} & \second{81.23} & -- & -- & -- & -- & -- & -- \\
SCRWKV~\cite{zhang2026scrwkv} & 77.56 & 78.11 & \first{76.55} & \second{78.26} & 77.40 & 81.06 & \second{82.45} & \second{83.13} & 82.13 & \first{86.55} & \second{84.28} & \first{85.12} \\
RIFT-T~\cite{liu2026rethinking} & 77.8 & \second{78.7} & -- & -- & 77.5 & 81.2 & 80.8 & 81.4 & -- & -- & 82.6 & 83.9 \\
\textbf{\xloom\ (Ours)} & \first{80.40} & \first{81.02} & 76.19 & \first{84.86} & \first{80.29} & \first{83.05} & 82.05 & 82.65 & \second{82.65} & 85.48 & 84.04 & 84.76 \\
\bottomrule
\end{tabularx}
\caption{Comparison with SoTA methods on four datasets (Crack500, DeepCrack, CrackMap, and TUT). The best results are highlighted in \colorbox{bestcolor}{\textbf{orange}}, and the second-best in \colorbox{secondcolor}{yellow}.}
\label{tab:main}
\vspace{-4mm}
\end{table*}

\subsection{Datasets \& Metrics}
\paragraph{Datasets} We evaluate on four public datasets: Crack500~\cite{zhang2016crack500,yang2020fphbn}, DeepCrack~\cite{liu2019deepcrack}, CrackMap~\cite{katsamenis2023crackmap}, and TUT~\cite{liu2026crackscf}. We follow the train/val/test splits released by SCSegamba~\cite{liu2025scsegamba} (ratio 7:1:2).
\vspace{-2mm}
\paragraph{Metrics} Using the evaluation code of SCSegamba~\cite{liu2025scsegamba}, we evaluate \xloom with six metrics: Precision (P), Recall (R), F1 score, Optimal Dataset Scale (ODS), Optimal Image Scale (OIS)~\cite{arbelaez2011contour} and mean Intersection over Union (mIoU). ODS uses the single threshold that is best for the whole test set, OIS takes the best threshold of each image:

\begin{align}
    \mathrm{ODS} &= \max_{\tau} \frac{1}{K}\sum_{i=1}^{K} F_{\tau,i},
    \label{eq:ods}\\
    \mathrm{OIS} &= \frac{1}{K}\sum_{i=1}^{K} \max_{\tau} F_{\tau,i},
    \label{eq:ois}
\end{align}
where $F_{\tau,i}$ is the F1 score of test image $i$ at threshold $\tau\in\{0,0.01,\dots,0.99\}$ and $K$ is the number of test images. Like ODS, mIoU takes its best threshold for all images:
\begin{equation}
    \mathrm{mIoU} = \max_{\tau} \frac{1}{K}\sum_{i=1}^{K} \frac{\mathrm{IoU}^{\mathrm{c}}_{\tau,i}+\mathrm{IoU}^{\mathrm{b}}_{\tau,i}}{2},
    \label{eq:miou}
\end{equation}

where $\mathrm{IoU}^{\mathrm{c}}_{\tau,i}$ and $\mathrm{IoU}^{\mathrm{b}}_{\tau,i}$ are the crack and background IoUs of image $i$ at threshold $\tau$.


\subsection{Implementation Details}
\paragraph{Experimental Setup} \xloom is implemented in PyTorch 2.11.0 and trained from scratch on an NVIDIA RTX PRO 6000 Blackwell GPU, with a batch size of 16 for TUT and Crack500 and 8 for DeepCrack and CrackMap. We use AdamW~\cite{loshchilov2019adamw} (learning rate $5{\times}10^{-4}$, weight decay $10^{-4}$) with cosine annealing~\cite{loshchilov2017sgdr} to $10^{-6}$ over 200 epochs and clip gradient values to $[-0.5,0.5]$. Images are resized to $512{\times}512$, normalized with ImageNet statistics and, during training, augmented with a random rotation by an angle in $[-90^\circ,90^\circ]$ ($p{=}0.5$) and vertical and horizontal flips ($p{=}0.5$). We fix the random seed to 1 for reproducibility and test the checkpoint that performs best on the validation set.

\vspace{-4mm}
\paragraph{Baseline Methods} To comprehensively evaluate the effectiveness of the proposed model, we benchmark \xloom against 14 SoTA methods: RIND~\cite{pu2021rindnet}, SFIAN~\cite{cheng2024sfian}, CTCrackSeg~\cite{tao2023ctcrackseg}, DTrCNet~\cite{xiang2023dtrcnet}, Crackmer~\cite{wang2024crackmer}, SimCrack~\cite{jaziri2024simcrack}, CSMamba~\cite{liu2024cmunet},
PlainMamba~\cite{yang2024plainmamba},
MambaIR~\cite{guo2024mambair},
SCSegamba~\cite{liu2025scsegamba},
CrackSSM~\cite{gu2026crackssm},
MixerCSeg~\cite{zhao2026mixercseg},
SCRWKV~\cite{zhang2026scrwkv}, and RIFT-T~\cite{liu2026rethinking} .  

\subsection{Comparison with SoTA Methods}

As shown in Table~\ref{tab:main}, we report six metrics on four benchmarks and adopt F1 and mIoU as the primary metrics. The results of RIND to MambaIR are those reported by SCSegamba~\cite{liu2025scsegamba}, and those of SCSegamba, CrackSSM, MixerCSeg, SCRWKV and RIFT-T are taken from their own papers. \xloom\ achieves superior or competitive performance across all four public datasets. Specifically, on Crack500, \xloom\ achieves an F1 score of 79.16\% and an mIoU of 79.75\%, outperforming the second-best method, RIFT-T~\cite{liu2026rethinking}, by 0.76\% and 0.55\%, respectively. On CrackMap, \xloom\ also achieves the best results among the compared methods (80.29\% F1 and 83.05\% mIoU), leading the second-best method by 2.12\% and 1.82\%, respectively. Although \xloom does not rank first on DeepCrack or TUT, it trails the best results by 1.03\% F1 and 0.21\% mIoU on DeepCrack, where it ranks second, and by 0.46\% F1 and 0.36\% mIoU on TUT. \xloom obtains these results with only ${\sim}$0.1\,M parameters, 4.8$\times$ fewer than the smallest compared method, RIFT-T (Table~\ref{tab:complexity}), which it outperforms on every reported metric.

\subsection{Complexity Analysis}

\begin{table}[t]
\centering
\footnotesize
\setlength{\tabcolsep}{4pt}
\begin{tabular}{lcccc}
\toprule
Methods & Year & Params (M) & FLOPs (G) & Size (MB) \\
\midrule
RIND~\cite{pu2021rindnet} & ICCV 2021 & 59.39 & 695.77 & 453 \\
SFIAN~\cite{cheng2024sfian} & T-ITS 2024 & 13.63 & 84.57 & 56 \\
CTCrackSeg~\cite{tao2023ctcrackseg} & ICIP 2023 & 22.88 & 39.47 & 174 \\
DTrCNet~\cite{xiang2023dtrcnet} & AutCon 2023 & 63.45 & 123.20 & 317 \\
Crackmer~\cite{wang2024crackmer} & AutCon 2024 & 5.90 & 14.94 & 43 \\
SimCrack~\cite{jaziri2024simcrack} & WACV 2024 & 29.58 & 286.62 & 225 \\
CSMamba~\cite{liu2024cmunet} & arXiv 2024 & 35.95 & 145.84 & 233 \\
PlainMamba~\cite{yang2024plainmamba} & BMVC 2024 & 16.72 & 73.36 & 96 \\
MambaIR~\cite{guo2024mambair} & ECCV 2024 & 10.34 & 47.32 & 79 \\
SCSegamba~\cite{liu2025scsegamba} & CVPR 2025 & 2.80 & 18.16 & 37 \\
CrackSSM~\cite{gu2026crackssm} & CVPR 2026 & 2.95 & 4.69$^\dagger$ & \second{15} \\
MixerCSeg~\cite{zhao2026mixercseg} & CVPR 2026 & 2.54 & 2.05 & -- \\
SCRWKV~\cite{zhang2026scrwkv} & ICML 2026 & 1.22 & 22.78 & 28 \\
RIFT-T~\cite{liu2026rethinking} & arXiv 2026 & \second{0.47} & \second{1.39} & -- \\
\midrule
\textbf{\xloom\ (Ours)} & 2026 & \first{0.097} & \first{1.05} & \first{1.55} \\
\bottomrule
\end{tabular}
\caption{Comparison of complexity with other methods. The best results are highlighted in \colorbox{bestcolor}{\textbf{orange}}, and the second-best in \colorbox{secondcolor}{yellow}. $^\dagger$Measured at $448{\times}448$.}
\label{tab:complexity}
\end{table}

Since model efficiency is a core focus of this work, Table~\ref{tab:complexity} compares the complexity of \xloom with state-of-the-art methods. Following SCSegamba~\cite{liu2025scsegamba}, we measure the computational cost by FLOPs, the model capacity by the number of parameters (Params) and the storage by the model size. For \xloom, FLOPs are counted as multiply-accumulates for a $512{\times}512$ input, and the model size is that of the checkpoint including the optimizer state. While the values of RIND to MambaIR are those reported by SCSegamba~\cite{liu2025scsegamba}, the other methods' values are taken from their own papers, and CrackSSM reports its FLOPs at $448{\times}448$. \xloom\ is the lightest model in Table~\ref{tab:complexity} on all three metrics, with only 0.097\,M parameters, 1.05\,G FLOPs and a model size of 1.55\,MB. Compared with the second-best method on each metric, it reduces the parameters by 79.3\% (4.8$\times$ fewer than RIFT-T), the FLOPs by 24.5\% (1.32$\times$ fewer than RIFT-T) and the model size by 89.7\% (9.7$\times$ smaller than CrackSSM). At this cost, \xloom achieves the best mIoU on Crack500 and CrackMap and remains competitive on DeepCrack and TUT, so it is well suited to platforms with tight storage and FLOPs budgets.

\begin{figure*}[!h]
\centering
\includegraphics[width=\textwidth]{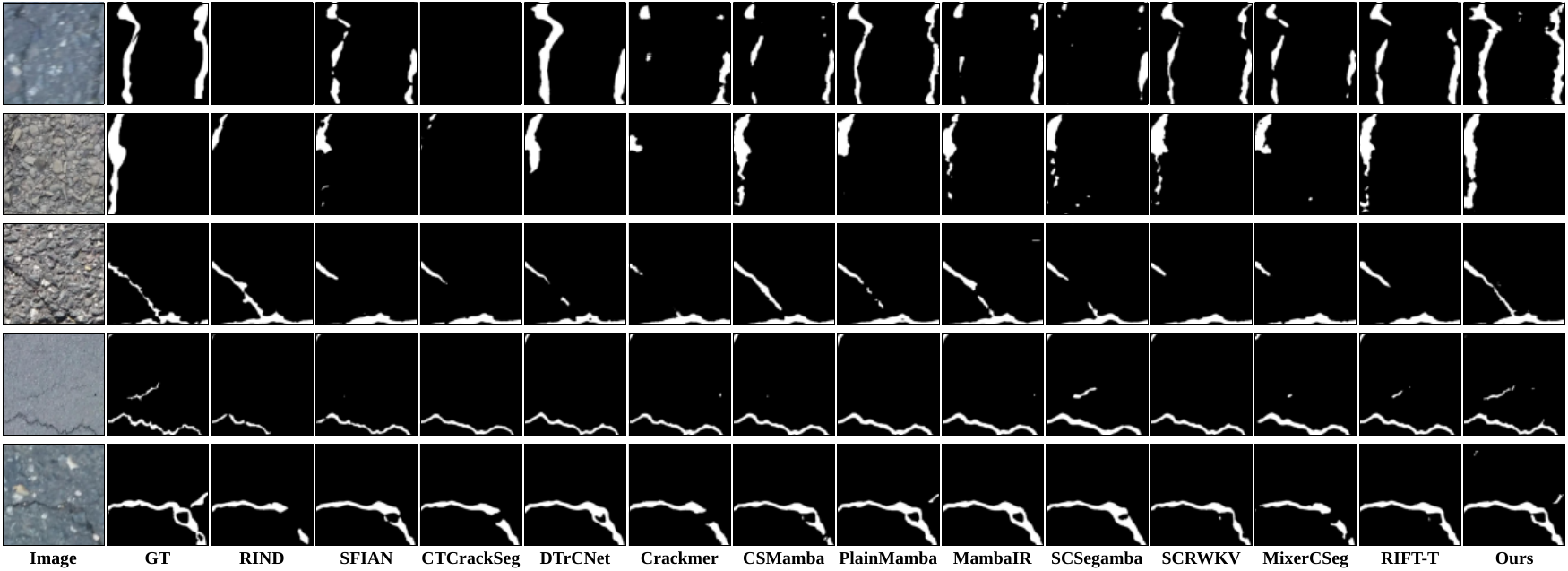}
\caption{Visualization of crack segmentation results on the Crack500 dataset against SoTA methods. \xloom produces more complete and continuous crack predictions with fewer false positives across challenging scenarios.}
\label{fig:visualization}
\end{figure*}

\subsection{Ablation Study}

\begin{table}[!h]
\centering
\footnotesize
\setlength{\tabcolsep}{4pt}
\begin{tabular}{lcccc}
\toprule
Variant & F1$\uparrow$ & mIoU$\uparrow$ & Param.$\downarrow$ & FLOPs$\downarrow$ \\
\midrule
\xloom & 79.16 & 79.75 & 97,159 & 1.05\,G \\
\midrule
RepStrip & 78.87 & 79.57 & 
94,583 & 0.88\,G \\
RMSA  & 78.77 & 79.41 & 112,767 & 1.07\,G \\
LRG  & 77.83 & 79.29 & 94,601 & 1.00\,G \\
SplitFuse & 79.03 & 79.72 & 97,159 & 1.26 G \\
\bottomrule
\end{tabular}
\caption{Ablation study on the core components of \xloom on the Crack500 dataset.}
\label{tab:ablation_crack500}
\vspace{-4mm}
\end{table}

\paragraph{Ablation Study on Core Components.}
\label{ab:core}
In Table~\ref{tab:ablation_crack500}, we replace one component of \xloom at a time by a common alternative and keep the rest of the network and the training recipe unchanged: RepStrip by a residual DSC block with a single $3{\times}3$ kernel, RMSA by standard four-head MHSA, the LRG gates by plain skip connections, and SplitFuse by concatenation-based fusion. No replacement improves both F1 and mIoU, but most accuracy differences are small, so each choice rests mainly on its cost. RMSA saves 15,608 parameters over standard MHSA without losing accuracy, and SplitFuse needs 1.05\,G instead of 1.26\,G FLOPs (17\% less) with the same parameters and almost the same accuracy. The DSC block saves 2,576 parameters and 0.17\,G FLOPs and plain skip connections save 2,558 parameters, but they lower mIoU by 0.18 and 0.46 and F1 by 0.29 and 1.33, respectively.

\begin{table}[!h]
  \centering
  \small
  \begin{tabular}{lcccc}
    \toprule
    Sharing structure        & F1    & mIoU  & Param.  & FLOPs  \\
    \midrule
    No sharing               & 79.34 & 79.94 & 209,311 & 1.05 G \\
    Within enc./dec.         & 79.07 & 79.60 & 134,543 & 1.05 G \\
    Cross enc.--dec.         & 78.88 & 79.66 & 134,543 & 1.05 G \\
    All four (XLoom)         & 79.16 & 79.75 & 97,159  & 1.05 G \\
    \midrule
    No Loom stages           & 75.30 & 78.84 & 46,783  & 0.99 G \\
    \bottomrule
  \end{tabular}
  \caption{Ablation study on transformer sharing on the Crack500 dataset: different ways of sharing the transformer among the stages E4, E5, D2 and D3.}
  \label{tab:sharing}
\end{table}

\paragraph{Ablation Study on Transformer Sharing.} \label{ab:share}
In Table~\ref{tab:sharing}, we compare four ways of sharing the transformer among the stages E4, E5, D2 and D3: no sharing (one transformer per stage), sharing within the encoder and within the decoder, sharing across the encoder and decoder at the same resolution, and sharing one transformer among all four stages (\xloom). Since the four sharing schemes run a transformer at the same four stages, they have the same FLOPs (1.05\,G) and differ only in parameters. Full sharing reduces the parameters by 53.6\% (from 209,311 to 97,159) compared with no sharing, and by 27.8\% compared with the two pairwise schemes. Although the unshared model needs 2.2$\times$ the parameters, \xloom\ trails it by only 0.19 mIoU and 0.18 F1, so the stage-specific transformers are largely redundant and a single shared transformer is enough for the whole network. In contrast, removing the Loom stages causes the largest drop in our ablations: the network has only 46,783 parameters but loses 0.91 mIoU and 3.86 F1, so the Loom stages are needed.

\subsection{Visualization}
Figure~\ref{fig:visualization} compares the predictions of \xloom with those of 12 state-of-the-art methods on Crack500. RIND, SFIAN, CTCrackSeg, DTrCNet, Crackmer and SCRWKV are retrained with their official code and published settings, and CSMamba, PlainMamba and MambaIR with the settings of SCSegamba, while SCSegamba, MixerCSeg and RIFT-T are shown with their officially released predictions. We leave out SimCrack, whose release is designed for training on simulated cracks and has no trained weights, and CrackSSM, whose release lacks both the core Mamba module and trained weights.
In these examples, \xloom predicts more complete and continuous cracks, such as the two vertical cracks in the first row, the crack on the rough texture in the second row and the faint crack in the fourth row.

\subsection{Attention Map Visualization}

\begin{figure}[!h]
\centering
\includegraphics[width=\linewidth]{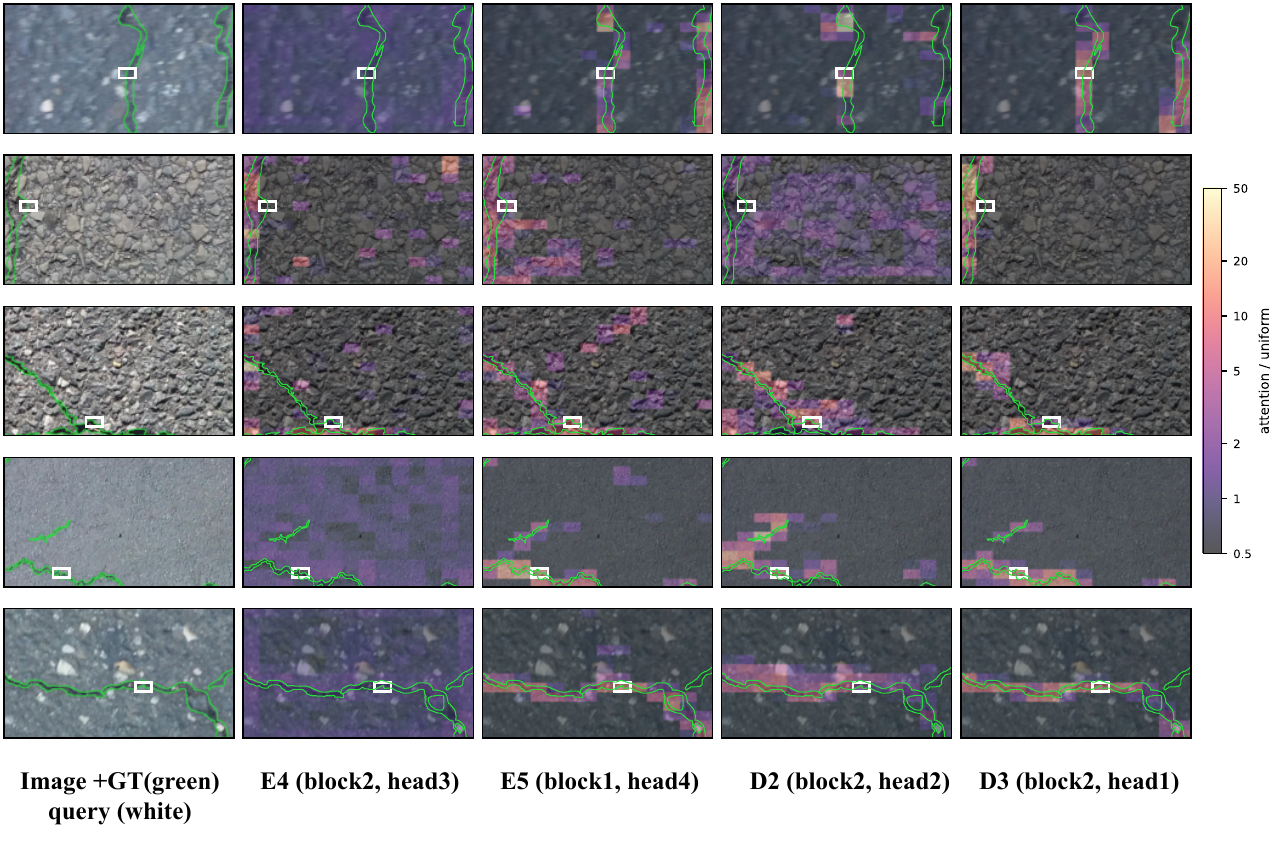}
\caption{Visualization of Loom-stage attention for a crack query (white box; ground truth in green).}
\label{fig:attention}
\vspace{-4mm}
\end{figure}

To understand what the shared transformer learns, we visualize its attention in Fig.~\ref{fig:attention}. For each image, we take a query token on the crack (white box) and show its attention over the $14{\times}14$ token grid at E4, E5, D2 and D3, each in the head that is most crack-specific on the validation set. In most panels, the query attends mainly to other crack regions, including distant parts of the same crack and other cracks (\eg, rows 1 and 4), whereas at E4 its attention spreads over the whole image in three rows. Thus, at every stage, the shared transformer links crack tokens to other crack tokens rather than to the background.

\section{Conclusion}
\label{sec:conclusion}
In this paper, we study how far a hybrid crack segmentation model can be shrunk by sharing its transformer. We find that, in our network, stage-specific transformers are largely redundant and one shared transformer is enough: sharing it removes 53.6\% of the parameters with only a slight drop in segmentation performance. Based on this finding, we propose \xloom, an ultra-light crack segmentation model with only 0.097\,M parameters. \xloom uses lightweight convolution layers to extract local features, and shares one two-block transformer across two encoder and two decoder stages at two resolutions to refine them with long-range dependency. Each Loom stage pools its features into a fixed $14{\times}14$ token grid, so the cost of the transformer does not grow with the input size. Compared with 14 recent methods, \xloom has the
fewest parameters, achieves new state-of-the-art mIoU on Crack500 and CrackMap, and is competitive on DeepCrack and TUT. In the future, we will deploy \xloom on real edge devices and explore transformer sharing in other dense prediction tasks.
\newpage
\section*{LLM Usage Statement}
We used a large language model (Claude, Anthropic) as a coding and writing assistant throughout this work. The LLM assisted in (i)~writing and debugging the training, evaluation and data-preparation scripts used to run the benchmark experiments, under the authors' specification of models, datasets and hyperparameters; (ii)~generating result tables and the plotting code for the figures; and (iii)~editing and polishing the text of the paper. The research questions, experimental design and all scientific claims are the authors' own. All numbers we report for \xloom\ were produced by our code and verified by the authors, and the baseline numbers in the main paper are taken from the cited papers. All LLM-generated text and code were reviewed by the authors, who take full responsibility for them.
{
    \small
    \bibliographystyle{ieeenat_fullname}
    \bibliography{main}
}

\end{document}